\documentclass{article}

     \usepackage[final]{tackling_climate_workshop_style}

\usepackage[utf8]{inputenc} 
\usepackage[T1]{fontenc}    
\usepackage{hyperref}       
\usepackage{url}            
\usepackage{booktabs}       
\usepackage{amsfonts}       
\usepackage{nicefrac}       
\usepackage{microtype}      
\usepackage{graphicx}
\usepackage{multirow}
\usepackage{xcolor}
\usepackage{float}
\usepackage{caption}
\usepackage{subcaption}

\title{\textit{IN-CONTEXT LEARNING WITH TABULAR FOUNDATION MODELS FOR METHANE EMISSION CLASSIFICATION}}

\author{%
  \textbf{Anju Gopinath}$^1$, \textbf{Prajay Vora}$^2$, \textbf{Stuart N. Riddick}$^3\thanks{Work done while at Energy Institute, Colorado State University.}$ , \textbf{Nikhil Krishnaswamy}$^1$,\\ \textbf{Pandarasamy Arjunan}$^4$, \textbf{Gerald P. Duggan}$^{5\star}$ \\[0.3em]
  $^1$Department of Computer Science, Colorado State University \quad $^2$Energy Institute, Colorado State University\\ $^3$Department of Science, Engineering and Aviation, University of the Highlands and Islands Perth \\
  $^4$Department of Cyber Physical Systems, Indian Institute of Science, India \quad $^5$TetraSoft, Fort Collins, Colorado \\[0.3em]
  \texttt{anju@colostate.edu}%
}
\begin{document}

\maketitle

\begin{abstract}
  Methane emissions from the natural gas production infrastructure can be roughly classified into ‘vented’, or expected during normal operation; or ‘fugitive’, which are emissions related to leaks. This classification is important because new regulations are being defined to impose fines on excessive fugitive emissions. Existing methods for this classification are manual and labor intensive Optical Gas Imaging (OGI) surveys or some form of on-site sensor measurements. The latter, while being less expensive than OGI methods, often have difficulties distinguishing between vented and fugitive emissions. Since fugitive methane emissions or ‘leaks’ need to be fixed in a time sensitive manner, automated classification using machine learning will be more efficient. In particular, we evaluate whether in-context learning (ICL) with a pretrained tabular foundation model delivers competitive results without task-specific neural parameter updates. Using Equipment, methane emission rate, event duration, and source height, we compare TabFM with Logistic Regression, Decision Tree, Random Forest, and XGBoost under a rolling 30-day history to 7-day future-test protocol. With the full 30-day history, Random Forest gives the strongest default-threshold Macro-F1 (0.921 ± 0.135), whereas TabFM provides the strongest ranking performance (AUROC 0.997 ± 0.007; AUPRC 0.996 ± 0.012). A controlled few-shot experiment further shows that with only 10 labeled examples per class, TabFM nearly matches Random Forest in Balanced Accuracy (0.840 vs. 0.841) and Macro-F1 (0.804 vs. 0.805) while achieving markedly higher AUROC (0.958 vs. 0.915). At 25 examples per class, TabFM reaches AUROC 0.989 ± 0.015 and AUPRC 0.983 ± 0.031. These findings suggest that ICL is particularly attractive when methane-specific labels are scarce and robust probabilistic discrimination is more important than optimizing a single fixed decision threshold. Data and code: \url{https://github.com/anjugopinath/methane-emissions-classification}.
\end{abstract}
\section{Pathway To Climate Impact}
As an anthropogenic source of methane, uncontrolled fugitive emissions from oil and gas production
sites have contributed to a change in the atmospheric chemical composition which is directly correlated to changes in global climate \citep{portner2022summary}, as such, methane has been identified as a key gas for mitigation if climate goals are to be achieved \citep{nisbet2019very}. Correctly identifying fugitive
emissions will help reduce methane emissions. For these reasons, an automated system that requires
minimal intervention, is cheap, accurate, computationally less expensive and that can be adapted to
various conditions will be highly beneficial in these scenarios. A machine learning approach is a
step closer in this direction.
\section{Introduction}
According to Allen et al. \citep{allen2015methane}, it is estimated that natural gas production in the United States will increase by $40\%$ by 2040, replacing other fuels. Although natural gas emissions have less green-house gas footprint than other fossil fuels, methane leaks in the natural gas supply chain can alter this since 1 kg of methane emissions is equivalent to between 28 and 120 kg of CO2 emissions (dependant on the time period over which the impact is measured). Methane emissions in the natural gas supply chain can broadly be classified as fugitive and vented. Currently, traditional methods involving various instruments like fixed ground monitors are employed to differentiate between fugitive
and vented emissions \citep{allen2015methane}. But these methods are often labor intensive and expensive since they require setting up instruments close to the emission source and requires continuous monitoring \citep{fox2019review}. Using machine learning to automate the classification between vented and fugitive emissions will help in building an automated and efficient solution. \\

A central practical limitation is the availability of labeled data. Verified Fugitive and Vented examples can be costly to obtain, and the number of labeled events available at a new facility, for a new equipment population, or during a new operating regime may be small. Methane behavior is also non-stationary: event rates, class proportions, equipment usage, and operating conditions can change with time. A model trained on several hundred historical observations can therefore perform well in one period while requiring retraining, threshold adjustment, or hyperparameter revalidation when the operating distribution changes. Prior methane analytics has largely relied on task-specific machine learning or deep learning. Optical-gas-imaging studies have used convolutional and video models to detect methane plumes and classify leak magnitude, but these methods depend on controlled releases and labeled imagery \citep{wang2022videogasnet}. Other plume-segmentation work has highlighted the limited availability of open annotated gas-imaging datasets and has constructed dedicated experimental datasets \citep{wang2024optical}. Structured sensor-based approaches have also used models such as Random Forest for natural-gas leakage warning and severity classification \citep{tan2024real}. These studies establish the value of supervised learning, but they also share a common operational requirement: a task-specific labeled dataset is collected and a model is fitted to that dataset. Tabular foundation models provide a different adaptation mechanism. Tabular foundation models are neural networks pretrained on many tabular prediction tasks. Instead of learning a new predictor from scratch for each dataset, these models are pretrained across large families of tabular tasks and use labeled examples from a new task as in-context demonstrations. TabPFN showed that in-context learning can provide strong predictions on small tabular datasets in a single forward pass \citep{hollmann2025accurate}, while TabICL extended the same principle to larger datasets \citep{qu2025tabicl}. TabFM follows this paradigm for heterogeneous mixed-type tables and allows task adaptation through context rather than gradient-based fine-tuning \citep{kong2026introducing}. TabFM implements alternating row and column attention, row compression and In-context learning (ICL) using a dedicated transformer that reduces the computation cost by
performing attention over the compressed data. Coupled with a massive synthetic dataset that captures complex feature relationships which is used to train the model, 
the model generalizes well to real-world data \citep{kong2026tabfm}. 
We make four contributions. First, we formulate Fugitive-versus-Vented methane classification as a mixed-type tabular prediction problem using the same physically meaningful feature set for all methods. Second, it evaluates conventional supervised learning and TabFM under a strict rolling chronological protocol. Third, it introduces a controlled few-shot/context-size benchmark using 5, 10, 20, and 25 labeled examples per class, with exactly the same sampled rows supplied to every model. Fourth, it distinguishes threshold-dependent classification quality from probabilistic discrimination and from pooled out-of-time performance, which provides a more complete view of deployment behavior. 
 \section{Methodology}
\subsection{Data Collection and Exploratory Data Analysis}

\begin{figure}[htbp]
    \centering
    \includegraphics[width=\textwidth]{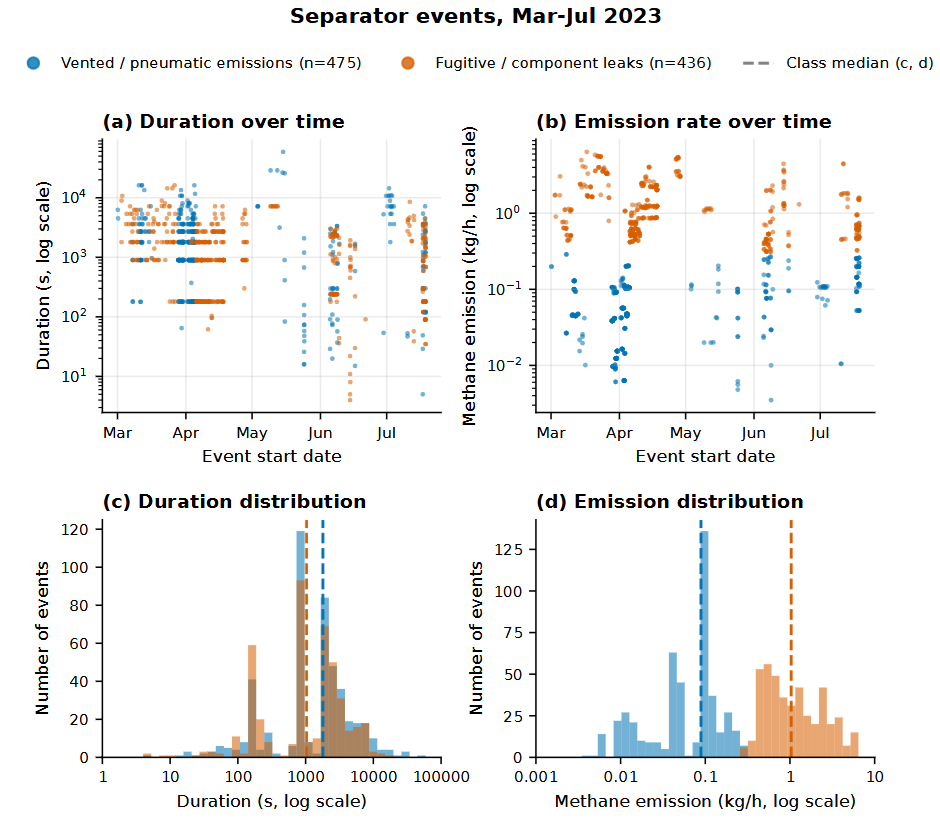}
    \caption{Separator Emission Characteristics}
    \label{fig:sep_emission_charac}
\end{figure}

The data was collected by trace gas analyzers (ppb sensitivity) placed downwind of controlled emissions sources at Location A in a range of atmospheric conditions. The site at Location A was developed to test the performance of technologies used in the localization, quantification etc. of
methane emissions. The site consists of simulated oil and gas pads with real production equipments modified to have hidden leak locations. The data we sourced from Location A for this particular task is labelled as vented/fugitive along with the type of emission source (Wellhead, Tank, Separator etc). 
A Wellhead is the location where a high-pressure mixture of oil, gas, and water comes out of the ground through a borehole. A Separator reduces the pressure of the incoming mixture to separate out the oil, gas, and water components into different streams.
We extract the necessary features (Table \ref{tab:features}) and format the data in a way that is suited for applying Machine Learning. An Exploratory Data Analysis (EDA) plot is shown in Figure \ref{fig:sep_emission_charac}.
\begin{table}[ht]
\centering
\scriptsize
\label{tab:features}
\begin{tabular}{lll}
\toprule
\textbf{Feature} & \textbf{Type} & \textbf{Description} \\
\midrule
Equipment 
& Categorical 
& Equipment associated with the emission source \\

Methane Emission (kg/h) 
& Numerical 
& Estimated methane emission rate for the event \\

Duration (seconds) 
& Numerical 
& Duration of the emission event \\

Height (m) 
& Numerical 
& Height associated with the emission source \\

Emission Category 
& Target 
& Fugitive = 1; Vented = 0 \\
\bottomrule
\end{tabular}
\caption{Description of features used for emission event classification.}
  \label{tab:features}
\end{table}
\vspace{-2em}


\vspace{-1em}
\vspace{-2em}

\subsection{Conventional machine-learning baselines and in-context learning with TabFM}
The benchmark includes a Majority Dummy classifier, Logistic Regression (LR), Decision Tree (DT), Random Forest (RF), and XGBoost. For the conventional methods, Equipment is one-hot encoded and the numerical predictors are standardized using only the corresponding historical training data. LR uses class-balanced weighting and up to 5,000 iterations. DT uses balanced class weights with a minimum leaf size of two. RF uses 500 trees, balanced class weighting, a minimum split size of five, and a minimum leaf size of two. XGBoost uses 500 estimators, learning rate 0.05, maximum depth five, minimum child weight two, subsampling 0.8, column subsampling 0.8, and a binary logistic objective.
A fresh preprocessing pipeline and supervised model are fitted within each chronological fold. No preprocessing statistics or fitted parameters are carried from a future test period into a historical training period.

TabFM differs from the supervised baselines in how it adapts. In conventional learning, historical methane examples are used to estimate task-specific model parameters. In TabFM, pretrained neural parameters remain fixed; labeled historical rows form an in-context demonstration set C = {(x1,y1), ..., (xn,yn)}, and a new query xq is predicted directly from the pair (C, xq). The methane dataset therefore changes the context supplied to the model, but does not update the pretrained neural weights.
The mixed-type DataFrame is passed directly to TabFM without manually one-hot encoding Equipment or externally standardizing the numerical variables. This makes the method operationally attractive when new labeled events arrive and rapid adaptation is required without training a new task-specific neural model or conducting a new hyperparameter search.
\subsection{Few-shot/context-size protocol}
The few-shot benchmark directly tests label efficiency. For every chronological fold, the preceding 30-day window defines the candidate context/training pool. From this pool, we sample exactly k examples from each class, where k $\in$ {5, 10, 20, 25}. The resulting context sizes are 10, 20, 40, and 50 labeled events, respectively. The same sampled rows are supplied to LR, DT, RF, XGBoost, and TabFM so that differences cannot be attributed to different training examples.
Each shot setting is repeated five times using different deterministic random seeds. Within a given fold, shot setting, and repeat, the sampled context is balanced by construction. For TabFM, the sampled labeled rows are used as in-context demonstrations; for the supervised baselines, the same rows are used to fit the corresponding classifier. The future 7-day test interval is never used for context construction, model fitting, or sample selection.
The maximum setting is capped at 25 examples per class because the smallest minority-class historical pool contains only 28 Vented events (Fold 7). Using 25 therefore allows all shot settings to be evaluated under the same 14-fold temporal protocol while retaining some sampling variability in every fold.
\section{Results, Discussion and Limitations}
The full-context benchmark (Table \ref{tab:full-context-results}) uses all labeled observations available in each 30-day historical window. Random Forest provides the strongest average hard-classification performance, while TabFM provides the strongest ranking performance. This establishes an important baseline: conventional machine learning is already highly effective when several hundred recent labeled examples are available, so the motivation for ICL must be evaluated in terms of label efficiency, adaptation, and stable discrimination rather than a universal improvement in every threshold-dependent metric. Additional results are given in the Appendix.

\begin{table}[htbp]
\centering

\label{tab:full_context_threshold}
\resizebox{\textwidth}{!}{%
\begin{tabular}{lccccccc}
\hline
\textbf{Model} &
\textbf{Accuracy} &
\textbf{Bal. Acc.} &
\textbf{Precision} &
\textbf{Recall} &
\textbf{Specificity} &
\textbf{F1} &
\textbf{Macro-F1} \\
\hline

Majority Dummy
& $0.564 \pm 0.328$
& $0.500 \pm 0.196$
& $0.552 \pm 0.347$
& $0.857 \pm 0.363$
& $0.083 \pm 0.289$
& $0.643 \pm 0.338$
& $0.368 \pm 0.231$ \\

Logistic Regression
& $0.879 \pm 0.127$
& $0.853 \pm 0.176$
& $0.878 \pm 0.298$
& $0.735 \pm 0.338$
& $0.971 \pm 0.060$
& $0.782 \pm 0.318$
& $0.786 \pm 0.201$ \\

Decision Tree
& $0.929 \pm 0.116$
& $0.902 \pm 0.156$
& $0.924 \pm 0.266$
& $0.826 \pm 0.309$
& $0.974 \pm 0.091$
& $0.858 \pm 0.285$
& $0.893 \pm 0.177$ \\

Random Forest
& $0.968 \pm 0.042$
& $0.958 \pm 0.070$
& $0.975 \pm 0.067$
& $0.949 \pm 0.118$
& $0.961 \pm 0.094$
& $0.956 \pm 0.078$
& $0.921 \pm 0.135$ \\

XGBoost
& $0.936 \pm 0.074$
& $0.917 \pm 0.075$
& $0.946 \pm 0.111$
& $0.930 \pm 0.127$
& $0.887 \pm 0.130$
& $0.928 \pm 0.093$
& $0.879 \pm 0.135$ \\

TabFM
& $0.955 \pm 0.048$
& $0.939 \pm 0.067$
& $0.979 \pm 0.066$
& $0.922 \pm 0.126$
& $0.948 \pm 0.100$
& $0.943 \pm 0.080$
& $0.903 \pm 0.131$ \\

\hline
\end{tabular}%
}
\caption{Full-context threshold-dependent performance (mean $\pm$ SD across rolling folds).}
\label{tab:full-context-results}
\end{table}

\vspace{-1em}
The distinction between classification and ranking is operationally important. Macro-F1, Balanced Accuracy, and MCC depend on a particular decision threshold, while AUROC and AUPRC measure how well the model orders events across thresholds. TabFM’s near-perfect full-context AUROC/AUPRC and its strong few-shot ranking indicate that its scores could be especially useful when an operator wishes to prioritize events for inspection, vary the alarm threshold according to cost, or calibrate thresholds for different facilities. Random Forest is the stronger default (Macro-F1 0.921 vs. 0.903 for TabFM). TabFM is preferable when labels are scarce (about 10-25 per class), when scores are used to rank events for inspection, or when thresholds must be set per facility. At 5 shots per class, XGBoost returned a constant prediction in every fold (AUROC 0.500, MCC 0.000). We believe this reflects our fixed regularization (minimum child weight of 2) preventing any split on 10 rows, rather than an inherent limitation of gradient boosting. We did not tune baselines for the few-shot regime, so this row should be read as default-configuration behavior; tuned baselines might narrow the gaps reported at small context sizes. TabFM attains the highest AUROC/AUPRC but not the highest MCC or Macro-F1, indicating that its ranking quality is not fully reflected in decisions at the default 0.5 threshold. A plausible explanation is that its probabilities are not calibrated to the class balance of each future test week, which varies considerably across folds. We did not evaluate calibration or tune thresholds, so we cannot quantify this effect. Per-facility threshold selection and calibration are natural follow-ups, and we flag the ranking advantage as a potential benefit, not a demonstrated improvement in deployed classification. We use four predictors, and methane emission rate appears strongly discriminative, which may favor tree ensembles that can threshold a single dominant feature. We did not run feature ablations, so we cannot say whether TabFM’s relative performance would change with the feature set. Richer inputs, such as wind conditions, time of day, pad layout, and sensor distance, are available in some deployments and may favor a model with greater capacity to capture interactions. We leave this to future work. Tree ensembles are fitted once per period and are cheap at prediction time. TabFM requires no fitting, but processes the labeled context at every prediction, so inference cost grows with context size and is typically higher. We did not benchmark runtime. In a monitoring workflow, TabFM scores could rank detected events for operator review, with the context refreshed as newly verified labels arrive. Integration with existing sensor and OGI workflows, and a cost comparison, are left for future work.

The current study also exposes several limitations. First, the task uses only four predictors and methane emission magnitude appears to contain substantial discriminative information, making tree models naturally competitive and potentially allowing relatively simple decision rules to perform well. Second, the evaluation measures temporal transfer within a single dataset rather than true generalization to unseen facilities or measurement campaigns. Third, some future test weeks are single-class or nearly single-class, which makes per-fold class-balanced metrics statistically fragile. Fourth, TabFM inference is computationally heavier than tree ensembles because labeled context is processed at prediction time. Fifth, all data come from a single test facility. Real field sites differ in equipment age, measurement noise, meteorology, and in how vented and fugitive labels are assigned. Our rolling protocol therefore measures temporal transfer within one site, not generalization to unseen facilities, and the absolute metrics reported here should not be assumed to hold in field deployment. Evaluation across sites and measurement campaigns is an essential next step.
\section{Conclusion}
This study evaluates in-context learning with a tabular foundation model for classifying Fugitive and Vented methane emission events under realistic chronological evaluation. With the complete 30-day historical context, Random Forest remains the strongest default-threshold classifier, while TabFM achieves the best and most stable AUROC/AUPRC. The few-shot experiment provides the strongest evidence for the relevance of ICL: with only 10 labeled examples per class, TabFM essentially matches Random Forest in Balanced Accuracy, Macro-F1, and MCC while providing substantially better probabilistic discrimination. As context increases to 20–25 examples per class, hard-label performance approaches saturation but TabFM ranking continues to improve, reaching AUROC 0.989 ± 0.015 at 25 shots per class. The results therefore support a complementary rather than replacement view of tabular foundation models. Conventional tree ensembles remain excellent when a well-labeled training set is available and a fixed operating threshold is adequate. In-context tabular foundation models become particularly attractive when methane-specific labels are scarce, adaptation must be repeated across changing operating conditions, or the monitoring system benefits from robust probability ranking that can support flexible decision thresholds and prioritization.
\section{Acknowledgements}
We thank Prof. Sriram Ganapathi Subramanian, Assistant Professor and Canada Research Chair at the School of Computer Science, Carleton University for helpful discussions and early feedback on this work.
\newpage
\bibliographystyle{plainnat}
\bibliography{references}

\section{Appendix}
\begin{table}[htbp]
\centering
\scriptsize
\label{tab:full_context_ranking}
\begin{tabular}{lccc}
\hline
\textbf{Model} &
\textbf{AUROC} &
\textbf{AUPRC} &
\textbf{MCC} \\
\hline

Majority Dummy
& $0.500 \pm 0.000$
& $0.630 \pm 0.262$
& $0.000 \pm 0.000$ \\

Logistic Regression
& $0.928 \pm 0.109$
& $0.923 \pm 0.118$
& $0.548 \pm 0.377$ \\

Decision Tree
& $0.939 \pm 0.082$
& $0.915 \pm 0.150$
& $0.675 \pm 0.402$ \\

Random Forest
& $0.978 \pm 0.053$
& $0.973 \pm 0.072$
& $0.778 \pm 0.346$ \\

XGBoost
& $0.986 \pm 0.024$
& $0.985 \pm 0.037$
& $0.704 \pm 0.325$ \\

TabFM
& $0.997 \pm 0.007$
& $0.996 \pm 0.012$
& $0.747 \pm 0.331$ \\

\hline
\end{tabular}
\caption{Full-context ranking and correlation metrics (mean $\pm$ SD across rolling folds).}
\end{table}
\begin{table}[htbp]
\centering
\caption{Performance comparison across different numbers of shots per class.}
\label{tab:shots_per_class}
\resizebox{\textwidth}{!}{%
\begin{tabular}{c l c c c c c}
\hline
\textbf{Shots/class} & \textbf{Model} & \textbf{Bal. Acc.} & 
\textbf{Macro-F1} & \textbf{AUROC} & \textbf{AUPRC} & \textbf{MCC} \\
\hline

\multirow{5}{*}{5}
& Logistic Regression & $0.737 \pm 0.120$ & $0.653 \pm 0.133$ & $0.812 \pm 0.131$ & $0.844 \pm 0.177$ & $0.426 \pm 0.209$ \\
& Decision Tree      & $0.764 \pm 0.141$ & $0.713 \pm 0.147$ & $0.787 \pm 0.132$ & $0.789 \pm 0.212$ & $0.522 \pm 0.251$ \\
& Random Forest      & $0.769 \pm 0.121$ & $0.731 \pm 0.141$ & $0.890 \pm 0.074$ & $0.903 \pm 0.110$ & $0.539 \pm 0.236$ \\
& XGBoost            & $0.500 \pm 0.000$ & $0.321 \pm 0.038$ & $0.500 \pm 0.000$ & $0.630 \pm 0.262$ & $0.000 \pm 0.000$ \\
& TabFM              & $0.771 \pm 0.114$ & $0.698 \pm 0.123$ & $0.872 \pm 0.082$ & $0.888 \pm 0.122$ & $0.497 \pm 0.196$ \\
\hline

\multirow{5}{*}{10}
& Logistic Regression & $0.709 \pm 0.142$ & $0.647 \pm 0.140$ & $0.828 \pm 0.135$ & $0.860 \pm 0.165$ & $0.402 \pm 0.224$ \\
& Decision Tree      & $0.817 \pm 0.152$ & $0.774 \pm 0.184$ & $0.843 \pm 0.127$ & $0.828 \pm 0.191$ & $0.623 \pm 0.289$ \\
& Random Forest      & $0.841 \pm 0.125$ & $0.805 \pm 0.138$ & $0.915 \pm 0.086$ & $0.922 \pm 0.127$ & $0.669 \pm 0.223$ \\
& XGBoost            & $0.827 \pm 0.168$ & $0.802 \pm 0.206$ & $0.898 \pm 0.092$ & $0.893 \pm 0.132$ & $0.669 \pm 0.323$ \\
& TabFM              & $0.840 \pm 0.162$ & $0.804 \pm 0.185$ & $0.958 \pm 0.048$ & $0.950 \pm 0.102$ & $0.668 \pm 0.295$ \\
\hline

\multirow{5}{*}{20}
& Logistic Regression & $0.782 \pm 0.144$ & $0.715 \pm 0.149$ & $0.863 \pm 0.115$ & $0.885 \pm 0.150$ & $0.523 \pm 0.241$ \\
& Decision Tree      & $0.834 \pm 0.133$ & $0.816 \pm 0.148$ & $0.873 \pm 0.104$ & $0.859 \pm 0.175$ & $0.680 \pm 0.247$ \\
& Random Forest      & $0.867 \pm 0.144$ & $0.858 \pm 0.160$ & $0.965 \pm 0.049$ & $0.957 \pm 0.074$ & $0.750 \pm 0.275$ \\
& XGBoost            & $0.841 \pm 0.152$ & $0.825 \pm 0.175$ & $0.923 \pm 0.077$ & $0.926 \pm 0.107$ & $0.705 \pm 0.286$ \\
& TabFM              & $0.861 \pm 0.150$ & $0.842 \pm 0.165$ & $0.977 \pm 0.025$ & $0.975 \pm 0.041$ & $0.731 \pm 0.272$ \\
\hline

\multirow{5}{*}{25}
& Logistic Regression & $0.802 \pm 0.161$ & $0.735 \pm 0.150$ & $0.887 \pm 0.115$ & $0.887 \pm 0.142$ & $0.557 \pm 0.240$ \\
& Decision Tree      & $0.838 \pm 0.144$ & $0.814 \pm 0.168$ & $0.853 \pm 0.151$ & $0.836 \pm 0.216$ & $0.683 \pm 0.274$ \\
& Random Forest      & $0.868 \pm 0.125$ & $0.858 \pm 0.139$ & $0.965 \pm 0.055$ & $0.955 \pm 0.079$ & $0.754 \pm 0.226$ \\
& XGBoost            & $0.837 \pm 0.154$ & $0.822 \pm 0.179$ & $0.934 \pm 0.070$ & $0.934 \pm 0.076$ & $0.694 \pm 0.291$ \\
& TabFM              & $0.857 \pm 0.151$ & $0.840 \pm 0.151$ & $0.989 \pm 0.015$ & $0.983 \pm 0.031$ & $0.728 \pm 0.284$ \\
\hline

\end{tabular}%
}
\end{table}
\begin{table}[htbp]
\centering
\caption{Pooled out-of-time few-shot performance after averaging repeat-level probabilities per test event.}
\label{tab:pooled_fewshot}
\resizebox{\textwidth}{!}{%
\begin{tabular}{c l c c c c c}
\hline
\textbf{Shots/class} & \textbf{Model} & \textbf{Bal. Acc.} &
\textbf{Macro-F1} & \textbf{AUROC} & \textbf{AUPRC} & \textbf{MCC} \\
\hline

\multirow{5}{*}{5}
& Logistic Regression & 0.7901 & 0.7300 & 0.8918 & 0.9542 & 0.5309 \\
& Decision Tree      & 0.9068 & 0.8716 & 0.9536 & 0.9697 & 0.7622 \\
& Random Forest      & 0.8965 & 0.8621 & 0.9666 & 0.9852 & 0.7429 \\
& XGBoost            & 0.6976 & 0.6475 & 0.7341 & 0.8279 & 0.3618 \\
& TabFM              & 0.9126 & 0.8816 & 0.9732 & 0.9861 & 0.7778 \\
\hline

\multirow{5}{*}{10}
& Logistic Regression & 0.8006 & 0.7317 & 0.8912 & 0.9545 & 0.5512 \\
& Decision Tree      & 0.8465 & 0.8484 & 0.9465 & 0.9668 & 0.6969 \\
& Random Forest      & 0.9333 & 0.9187 & 0.9727 & 0.9869 & 0.8406 \\
& XGBoost            & 0.9053 & 0.8868 & 0.9553 & 0.9785 & 0.7790 \\
& TabFM              & 0.9452 & 0.9282 & 0.9830 & 0.9930 & 0.8604 \\
\hline

\multirow{5}{*}{20}
& Logistic Regression & 0.8449 & 0.7801 & 0.9558 & 0.9821 & 0.6312 \\
& Decision Tree      & 0.9541 & 0.9379 & 0.9738 & 0.9853 & 0.8794 \\
& Random Forest      & 0.9270 & 0.8972 & 0.9876 & 0.9944 & 0.8073 \\
& XGBoost            & 0.9176 & 0.8870 & 0.9758 & 0.9893 & 0.7880 \\
& TabFM              & 0.9260 & 0.8930 & 0.9912 & 0.9961 & 0.8019 \\
\hline

\multirow{5}{*}{25}
& Logistic Regression & 0.8455 & 0.7802 & 0.9436 & 0.9772 & 0.6324 \\
& Decision Tree      & 0.9049 & 0.8757 & 0.9655 & 0.9837 & 0.7647 \\
& Random Forest      & 0.9237 & 0.8987 & 0.9867 & 0.9944 & 0.8066 \\
& XGBoost            & 0.9066 & 0.8923 & 0.9683 & 0.9862 & 0.7879 \\
& TabFM              & 0.9285 & 0.8967 & 0.9928 & 0.9969 & 0.8081 \\
\hline

\end{tabular}%
}
\end{table}
\begin{figure}[htbp]
    \centering
\includegraphics[width=0.8\textwidth]{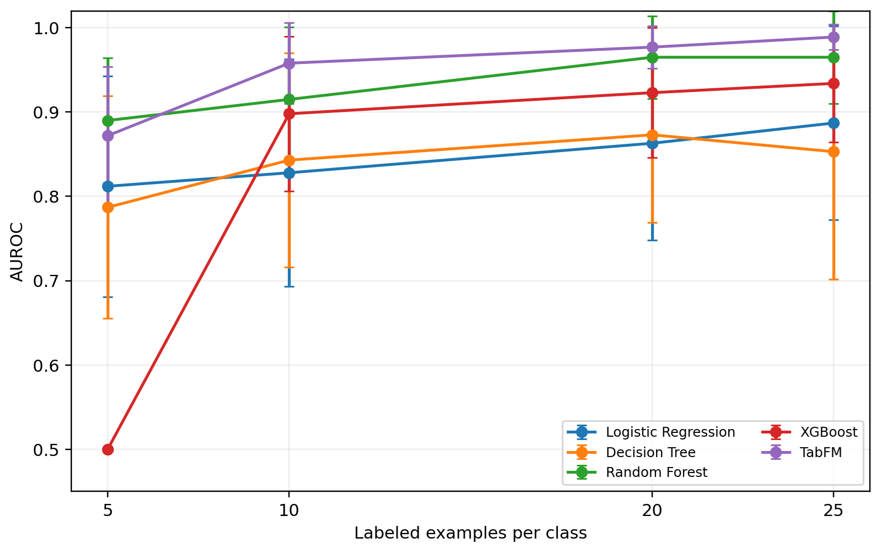}
    \caption{AUROC versus labeled examples per class. TabFM shows the clearest monotonic context-scaling trend and the smallest variability at 25 shots per class.}
\label{fig:auroc_labeled_examples_per_class}
\end{figure}
\begin{figure}[htbp]
    \centering
    \includegraphics[width=0.8\textwidth]{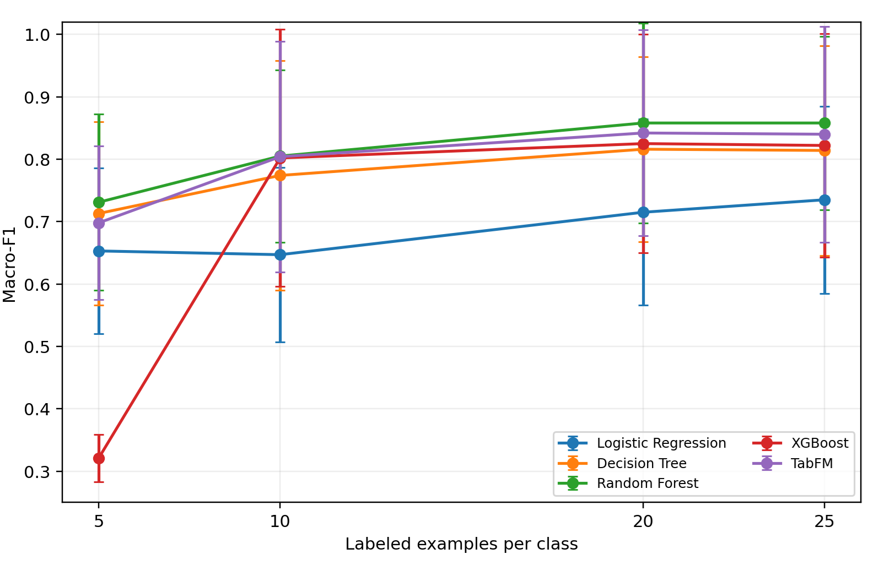}
    \caption{Macro-F1 versus labeled examples per class. Error bars denote temporal-fold standard deviation after averaging across five few-shot repeats within each fold.}
    \label{fig:macroF1_labeled_examples_per_class}
\end{figure}
\end{document}